\documentclass[11pt,letterpaper]{article}
\usepackage[margin=1in]{geometry}
\usepackage{amsmath,amssymb,amsthm}
\usepackage{graphicx,booktabs}
\usepackage{algorithm}
\usepackage{algpseudocode}
\usepackage[authoryear,round]{natbib}
\usepackage[hidelinks,hyperfootnotes=false]{hyperref}

\newtheorem{theorem}{Theorem}
\newtheorem{lemma}{Lemma}
\newtheorem{proposition}{Proposition}
\newtheorem{corollary}{Corollary}
\newtheorem{assumption}{Assumption}
\theoremstyle{remark}
\newtheorem{remark}{Remark}

\newcommand{\R}{\mathbb R}
\newcommand{\E}{\mathbb E}
\newcommand{\Prob}{\mathbb P}
\newcommand{\ind}[1]{\mathbf 1\{#1\}}
\newcommand{\Thetaenl}{\Theta^{+}}
\newcommand{\Jhat}{\widehat J}
\newcommand{\ghat}{\widehat g}
\newcommand{\Proj}{\Pi_\Theta}
\newcommand{\TV}{\mathrm{TV}}
\newcommand{\Gmap}{\mathcal G_\eta}

\title{Online Inventory Optimization via Data-driven Offline Simulation}
\author{Yuchen Hao, Feng Xu, and Jianqiang Hu\\[4pt]
  \small Department of Management Science, School of Management\\
  \small Fudan University, Shanghai, China}
\hypersetup{pdfauthor={Yuchen Hao, Feng Xu, Jianqiang Hu}}
\date{}

\begin{document}
\maketitle
\begingroup
\renewcommand{\thefootnote}{}
\footnotetext{Contact email: \href{mailto:fxu25@m.fudan.edu.cn}{\texttt{fxu25@m.fudan.edu.cn}}.}
\endgroup

\begin{abstract}
Inventory managers often tune parameterized replenishment policies online as operational data accumulate. Each update requires evaluating candidate policies, yet the data record only the costs of the policy in use. Evaluating a candidate by running it in the real system takes up operating periods and incurs real costs whenever the candidate is suboptimal. The challenge is thus to optimize the policy along a single trajectory of the real system while keeping these experimentation costs low.

We embed a data-driven offline simulator in the evaluation step of online policy optimization. The simulator computes the costs a candidate would have incurred under the observed realizations of uncertainties. It requires no distributional estimation, and accommodates temporally correlated demand and random lead times. For a fully backlogged \((s,S)\) system, we show that the evaluation error decays uniformly over the policy domain as data accumulate, so the guarantee also covers candidates chosen adaptively from the same data. Under the same gradient-based update rule, evaluating candidates with the simulator yields a faster convergence rate than evaluating them by deployment. Numerical experiments further show smaller final optimality gaps and lower variability across runs.

In operational systems with known dynamics and exogenous uncertainty, managers can build a simulator from operational data to evaluate alternative policies. Embedded in online optimization, the simulator allows the policy to be updated every period without deploying candidates for evaluation. Managers thus reach better policies faster and at lower experimentation cost.

\end{abstract}

\section{Introduction}

Inventory replenishment is commonly managed with parameterized policies such as base-stock and $(s,S)$ policies \citep{sethicheng1997}. The best parameters depend on the distributions of demand and lead times, which are rarely known in practice. A common practice is to adjust the parameters online as operational data accumulate, so that the policy improves while the system runs. The data then come from a single trajectory of the real system, generated under the deployed policies. We study this online policy optimization problem in a fully backlogged single-item $(s,S)$ system with possibly correlated demand and random lead times.

Adjusting the policy online requires knowing how alternative parameters would perform. A finite-difference gradient method, for example, evaluates several candidates near the current policy before each update. The trajectory, however, records only the costs of the policy in use, not those of the candidates. Facing the same demand, a candidate would have placed different orders and incurred different costs. Learning from operations therefore raises a policy evaluation problem: how to evaluate a policy that has never been run. A direct approach is to run the candidate in the real system for a block of future periods. We call this approach deployment-based evaluation, and the finite-difference method built on it deployment-based finite differences (DFD). Each evaluation then occupies its own block of periods, which incurs real costs whenever the candidate is suboptimal and limits how often the policy can be updated.

We address this evaluation problem with an offline simulator built from accumulated operational data. The simulator feeds the observed environmental uncertainties into the known inventory dynamics in chronological order, reconstructs the sample path the candidate would have followed, and then computes its costs. The simulator requires no distributional estimation and can preserve general dynamics of stochastic inputs, such as the temporal dependence in demand and random lead times. To illustrate the approach, we embed the simulator in a finite-difference gradient method, which we call the simulation-based finite-difference (SFD) method. In each period (or any fixed number of periods), the simulator evaluates candidates around the current policy using all data collected so far, and the resulting gradient estimate updates the policy for the next period. The policy can thus be updated every period from the entire history, and no candidate is deployed in the real system solely for evaluation.

Using one record both to select and to evaluate candidates raises a statistical question: do the evaluations remain accurate for policies chosen from the same history data? Existing policy-uniform guarantees rely on multiple independent trajectories \citep{madeka2022deep,xiemaxin2026} and do not directly apply to a single growing record. We establish a bound that holds uniformly over candidate policies, and hence covers candidates selected adaptively from the same data. After $T$ operating periods, the uniform mean-squared evaluation error is $O(\log T/T)$. As a consequence, SFD achieves an expected squared stationarity measure of $O((\log T/T)^{2/3})$, whereas DFD with the same update rule achieves only $O(T^{-2/5})$. In numerical experiments, SFD attains smaller mean final out-of-sample optimality gaps than DFD, with less variation across runs. These results indicate that the accumulated record can support more frequent candidate evaluation and policy updates with our proposed simulator.

Section~\ref{sec:literature} reviews the related literature. Section~\ref{sec:model} presents the model, develops the offline simulator, and embeds it in the online policy update. Section~\ref{sec:theory} establishes the theoretical guarantees and compares the proposed algorithm with the deployment-based benchmark. Section~\ref{sec:numerical} reports numerical experiments, and Section~\ref{sec:discussion} concludes. Proofs appear in the appendices.

\section{Literature Review}
\label{sec:literature}

Our work is related to two streams of literature: simulation-based evaluation
and optimization of inventory policies, and learning inventory policies from
data. We review each stream and then compare our paper with the most closely
related studies.

\subsection{Simulation-Based Evaluation and Optimization}

When the expected cost of an inventory policy has no closed form, simulation
offers a way to evaluate and optimize its parameters. Gradient estimation is
a central tool in this approach. \citet{lecuyer1990} provides a unified view
of infinitesimal perturbation analysis, score function, and likelihood ratio
estimators. For inventory systems, \citet{fu1994sample} derives sample-path
derivatives for $(s,S)$ policies, and \citet{bashyamfu1998} optimize $(s,S)$
policies under a service-level constraint. \citet{glassermantayur1995}
develop sensitivity analysis for base-stock levels in multiechelon systems,
and \citet{kunnumkaltopaloglu2008} compute optimal base-stock levels by
stochastic approximation. More recently, \citet{DaiHuZhu2023} propose a
gradient-based method to compute $(s,S)$ policies. When sample-path
derivatives are unavailable or unreliable, zeroth-order methods that estimate gradients using finite differences can be used. 

Simulation can evaluate different decisions under random inputs. Sample average approximation evaluates all decisions on a common set
of sampled scenarios \citep{Kleywegt2002}. Conventionally, these inputs are drawn from a fitted input model, meaning that any estimation error in the model inevitably propagates into the simulation outputs as
input uncertainty \citep{corlu2020}. Instead of drawing new inputs, reusing the earlier simulation experiments outputs is an alternative way to evaluate new decisions \citep{feng2017green}. \citet{zheng2020} apply this
idea to reinforcement learning, and \citet{linwangzhou2025} reuse historical
trajectories in natural policy gradient through importance sampling. When
the exogenous inputs of a dynamic system are independent of decisions, a recorded
input sequence can evaluate any candidate decision directly, which is a key property leveraged by
\citet{sinclair2023hindsight} for hindsight-based policy learning.

These methods either draw inputs from a known (or fitted) input model, or take a fixed set of samples as given prior to evaluation. In contrast, our simulator is driven by evolving operating record of the physical system. This record grows as the system operates, which can be used to select the candidate policies and evaluate their performance simultaneously.

\subsection{Learning Inventory Policies from Data}

When the demand distribution is unknown, inventory policies can be learned
from data. The literature differs in whether the data are collected before optimization begins or as the policy is updated.

In the offline setting, the data are available in advance.
\citet{Levi2007} show that sampling-based policies achieve near-optimal
performance with a bounded number of demand samples, and
\citet{leviperakisuichanco2015} sharpen these bounds for the data-driven
newsvendor. \citet{banrudin2019} incorporate covariates into newsvendor
decisions. For $(s,S)$ policies, \citet{BanGah2020} constructs confidence
intervals from censored demand data, and \citet{zhangyehaskell2025} analyze
how estimation error propagates to the performance of data-driven $(s,S)$
policies. For multi-period policies, \citet{madeka2022deep} build a simulator
from historical data and optimize policies through differentiable rollouts,
and \citet{alvo2023deep} also train policies on historical demand by
exploiting the fact that demand does not depend on the inventory decisions.
\citet{xiemaxin2026} establish uniform generalization bounds for structured
inventory policies, including $(s,S)$ policies with fixed ordering costs.
These guarantees rely on independent samples or on multiple independent
trajectories, such as the trajectories of different products in
\citet{madeka2022deep}.

In the online setting, data accumulate as the policy is updated.
\citet{burnetassmith2000} develop an adaptive ordering and pricing policy for
perishable products. \citet{huhrusmevichientong2009} propose a stochastic
gradient method for inventory systems with censored demand, and
\citet{huhetal2011} develop adaptive policies based on the Kaplan--Meier
estimator. \citet{Besbes2013} show how demand censoring changes learning in
the newsvendor problem, and \citet{Shi2016} extend gradient-based learning to
multiproduct systems with a capacity constraint. Subsequent work extends
online learning to lost-sales systems with lead times
\citep{huhjanakiraman2009,zhang2020,agrawaljia2022,Lyuchengyi2024}, uncertain
supplies \citep{chenjiangzhangzhou2024}, and cyclic or nonstationary demand
\citep{gong2024bandits,amiri2026nonstationary}. \citet{hihatfermanian2024}
study online selection among parameterized inventory policies. \citet{yuanluoshi2021} study online learning of \((s,S)\) policies with fixed ordering costs and censored sales. They exploit the convexity of the expected cycle cost in \(S\) for a fixed gap \(S-s\), combining stochastic gradient updates for \(S\) with bandit-based elimination of candidate gaps. In each learning epoch, they deploy a policy that generates enough sales information to simulate the active candidates. Their cycle-based analysis relies on zero lead times to reset on-hand inventory immediately, and on i.i.d. demand to ensure that future demands are independent of past realizations at each replenishment.

The two settings leave a gap. Offline guarantees for policy evaluation
require independent samples or trajectories, and online guarantees concern
the regret of specific algorithms rather than the accuracy of policy
evaluation. Table~\ref{tab:literature_comparison} compares our paper with the
three closest studies. 
\citet{xiemaxin2026} establish a uniform evaluation bound for a continuous class of $(s,S)$ policies using independent demand trajectories, permitting serial dependence within each trajectory. In their setting, deterministic lead times shift all order epochs by a constant amount, which preserves the delivery order and substantially simplifies the pathwise loss representation. \citet{madeka2022deep} allow both serially dependent demand and stochastic lead times in their inventory model. Their uniform backtesting bound uses independent product histories and covers a finite set of candidate policies. These two bounds obtain statistical precision by averaging across trajectories. The remaining question is whether evaluation error vanishes as one operating history grows. \citet{yuanluoshi2021} learn from such a growing record and use confidence bounds to compare active gap candidates. Their analysis controls the cumulative regret of the resulting algorithm. In this paper, we use a single growing operating record to evaluate a continuous class of \((s,S)\) policies in a fully backlogged system with fixed ordering costs, serially dependent demand, and stochastic lead times. The long-run average cost estimation error is uniformly bounded over policies and usable history prefixes, including for candidates selected from the same record.

\begin{table}[t]
\centering
\caption{Comparison with related studies.}
\label{tab:literature_comparison}
{\scriptsize
\setlength{\tabcolsep}{4pt}
\begin{tabular}{lccc}
\hline
Study
& \shortstack{Fixed ordering\\cost}
& \shortstack{One growing\\record}
& \shortstack{Policy-uniform\\evaluation} \\
\hline
\citet{xiemaxin2026}
& \(\checkmark\) & -- & \(\checkmark\) \\
\citet{madeka2022deep}
& -- & -- & \(\checkmark^{*}\) \\
\citet{yuanluoshi2021}
& \(\checkmark\) & \(\checkmark\) & -- \\
This paper
& \(\checkmark\) & \(\checkmark\) & \(\checkmark\) \\
\hline
\end{tabular}}
\par\smallskip
{\footnotesize\raggedright \emph{Note.} A checkmark indicates that the study covers the listed feature
or guarantee. \(*\) denotes uniform evaluation over a finite candidate set.\par}
\end{table}

\section{Model and Algorithm}
\label{sec:model}

\subsection{Model}
\label{subsec:model}
We study a single-item, discrete-time inventory system that evolves along a single trajectory while its policy is updated over time. Periods are indexed by $t=1,2,\ldots$. Demand $D_t$ is exogenous and fully
observed, and unmet demand is backlogged. Each order incurs a fixed cost
$K\ge0$. Positive and negative end-of-period net inventory incur per-unit
holding cost $h>0$ and backlog cost $b>0$, respectively. The system starts
with net inventory $x\in\R$ and no unreceived orders.

At the start of period $t$, after arrivals of previously placed orders,
let $X_t$ denote the observable inventory position, that is, net inventory
plus total unreceived quantity. Under a
fixed policy $\theta=(s,S)$, an order is placed if $X_t^\theta\le s$:
\begin{equation}\label{eq:order}
I_t^\theta=\ind{X_t^\theta\le s},\qquad
Q_t^\theta=(S-X_t^\theta)I_t^\theta.
\end{equation}
The $k$th order is placed in period $\tau_k^\theta$, has lead time $L_k$, and arrives at the beginning of period $\tau_k^\theta+L_k$. An order with zero lead time
arrives immediately after placement, before that period's demand.
Orders may overtake one another.

End-of-period net inventory and cost are
\begin{align}
Y_t^\theta
 &=x+\sum_{k:\,\tau_k^\theta+L_k\le t}Q_{\tau_k^\theta}^\theta
       -\sum_{u=1}^tD_u,\label{eq:net}\\
c_t^\theta&=KI_t^\theta+h(Y_t^\theta)^++b(-Y_t^\theta)^+.
\label{eq:cost}
\end{align}
The inventory position satisfies
\begin{equation}\label{eq:position}
X_{t+1}^\theta=X_t^\theta+Q_t^\theta-D_t
=\begin{cases}S-D_t,&X_t^\theta\le s,\\
X_t^\theta-D_t,&X_t^\theta>s.
\end{cases}
\end{equation}
For a fixed policy and demand path, order epochs and quantities therefore
do not depend on lead times.

The long-run objective is
\begin{equation}\label{eq:objective}
J(\theta)=\lim_{N\to\infty}\frac1N
\E\left[\sum_{t=1}^Nc_t^\theta\right],\qquad
\min_{\theta\in\Theta}J(\theta),
\end{equation}
where the expectation is taken over demands and lead times. By Lemma~\ref{lem:fixed} in
Section~\ref{sec:theory}, the limit exists and does not depend on $x$ or
the initial demand state.

\begin{assumption}[Policy domain]\label{ass:domain}
The feasible set $\Theta\subset\R^2$ is nonempty, compact, and convex.
For some $\delta_0>0$,
\[
\Thetaenl=\Theta+[-\delta_0,\delta_0]^2
\subset\{(s,S):s<S\}.
\]
\end{assumption}

\begin{assumption}[Markov demand]
\label{ass:demand}\label{ass:environment}
The demand sequence $(D_t)_{t\ge1}$ is a stationary Markov process. Its marginal distribution $F$ has density $f$ supported on
$\mathbb D=[d_{\min},d_{\max}]$, with $0<d_{\min}<d_{\max}<\infty$ and
$\|f\|_\infty\le\bar f<\infty$. Its transition kernel
$P(d,dy)=p(y\mid d)\,dy$ satisfies, for constants
$0<\kappa\le1\le\Lambda<\infty$,
\begin{equation}\label{eq:demand-transition}
\begin{gathered}
\kappa f(y)\le p(y\mid d)\le\Lambda f(y)\\
\text{for a.e. }y\text{ and every reachable }d.
\end{gathered}
\end{equation}
\end{assumption}
The lower bound in \eqref{eq:demand-transition} guarantees ergodicity.

\begin{remark}[Examples and related demand models]\label{rem:demand} No particular form of dependence is imposed. Assumption~\ref{ass:demand}
only requires the one-step transition density to be uniformly comparable to the
stationary marginal, with ratio bounded by \(\Lambda/\kappa\). This covers any
copula-based chain whose copula density is bounded above and bounded away from zero,
such as the FGM and Frank copulas. It also covers a stationary AR(1) demand process
supported on \(\mathbb D\) whenever its transition density satisfies
\eqref{eq:demand-transition}.
For the copula case, if adjacent demands have a copula density \(\varphi\) satisfying \(0<\underline{\varphi}\leq\varphi\leq\overline{\varphi}<\infty\), then \(p(y\mid d)=\varphi(F(d),F(y))f(y)\), and \eqref{eq:demand-transition} holds with \(\kappa=\underline{\varphi}\) and \(\Lambda=\overline{\varphi}\). Markov-modulated demand can instead be represented through an augmented state. Let \(Z_t\) be a stationary finite-state Markov chain with transition matrix \(P^{\mathrm{env}}=(P^{\mathrm{env}}_{ij})\), and let \(D_t\) have density \(f_j\) conditional on \(Z_t=j\), with demands conditionally independent given the regime sequence. Then \(\Xi_t=(Z_t,D_t)\) is Markov, with transition kernel
\[
P^{\Xi}\bigl((i,d),\{j\}\times dy\bigr)=P^{\mathrm{env}}_{ij}f_j(y)\,dy.
\]

This state-augmentation approach has also been used to represent correlated inputs in queueing models \citep{wang2026}. The same construction describes the dependence in our Markov-modulated experiment.
\end{remark}

\begin{assumption}[Order lead times]\label{ass:lead}
The actual-order lead times $(L_k)_{k\ge1}$ are i.i.d.\ with an
unknown distribution $G$ on $\{0,\ldots,\bar L\}$, where $\bar L<\infty$ is known,
and are independent of demand. $L_k$ is revealed when actual
order $k$ arrives. Order placement times and identities are recorded.
\end{assumption}
The observed lead times can therefore be assigned to the orders of any
candidate policy.

\begin{assumption}[Smooth objective]\label{ass:smooth}
$J$ has a $C^3$ extension to an open neighborhood of $\Thetaenl$. On a
neighborhood of $\Thetaenl$, its gradient is $L_J$-Lipschitz and its Hessian
is $L_H$-Lipschitz, for finite positive constants $L_J,L_H$.
\end{assumption}

Let $\mathcal F_n$ be the information available at the end of period $n$: demands through period $n$, actual orders,
arrivals, observed lead times, costs, and past policy decisions. The policy
deployed in period $n$ is $\mathcal F_{n-1}$-measurable. At the end of
period $n$, define the observed order prefix
\begin{equation}\label{eq:observed-prefix}
\begin{aligned}
M_n=\max\{m\ge0:{}&\text{actual orders }1,\ldots,m\\
&\text{have all arrived by }n\}.
\end{aligned}
\end{equation}
For example, suppose orders 1–3 and 5–6 have arrived by period \(n\), while order 4 has not arrived. Then \(M_n=3\), even though the lead times of orders 5 and 6 are known. When order 4 arrives, the observed order prefix extends through at least order 6.

\begin{remark}[Uniform state bounds]\label{rem:bounds}
Under any adapted policy sequence in $\Thetaenl$, at most $\bar L+1$
orders are unreceived, so net inventory and one-period costs are
uniformly bounded (Appendix~\ref{app:fixed}).
\end{remark}

\subsection{Algorithm}
\label{subsec:algorithm}
Each update requires the costs of candidate policies that have not been implemented. The simulator computes these costs by running the inventory dynamics under each candidate on the inputs recorded so far. Algorithm~\ref{alg:evaluate} evaluates one candidate offline, and Algorithm~\ref{alg:online}
gives the online optimization procedure. At time $n$, the inputs are
\[
D_{1:n}=(D_1,\ldots,D_n),\quad
L_{1:M_n}=(L_1,\ldots,L_{M_n}).
\]
A candidate $\theta$ starts from inventory level $x$, processes
demands in the order they occurred, and receives $L_k$ for its $k$th
order.

\begin{algorithm}[htbp]
\caption{Offline evaluation of a candidate policy}
\label{alg:evaluate}
\begin{algorithmic}[1]
\Require Demands $D_{1:n}$; lead times $L_{1:M_n}$ of the observed
         order prefix; candidate $\theta=(s,S)$.
\State Initialize inventory $x$, empty pipeline, order counter $k=0$,
       accumulated cost $\mathrm{TC}=0$, and elapsed periods $H=0$.
\For{$t=1,\ldots,n$}
  \State Process scheduled arrivals for period $t$.
  \State Compute inventory position and whether $\theta$ orders in period $t$.
  \If{an order is required and $k=M_n$}
    \State \textbf{break}
  \EndIf
  \If{an order is required}
    \State Set $k\gets k+1$ and place the order with lead time $L_k$.
    \State Process an immediate delivery if $L_k=0$.
  \EndIf
  \State Apply $D_t$ and add the ordering, holding, and backlog costs to $\mathrm{TC}$.
  \State Set $H\gets t$.
\EndFor
\State \Return $\mathrm{TC}/H$.
\end{algorithmic}
\end{algorithm}

Let $\tau_k^\theta$ be the candidate's $k$th order epoch on the demand
path, as determined by \eqref{eq:position}. Define
\begin{equation}\label{eq:sim-length}
H_n(\theta)=\min\{n,\tau_{M_n+1}^\theta-1\}.
\end{equation}
The offline estimate of $J(\theta)$ is
\begin{equation}\label{eq:sim-estimator}
\Jhat_n(\theta)=\frac{1}{H_n(\theta)}\sum_{u=1}^{H_n(\theta)}c_u^\theta,
\end{equation}
where $c_u^\theta$ follows \eqref{eq:net}--\eqref{eq:cost} with demands
$D$ and lead times $L$. For example, if $M_n=10$ and a
candidate would place its eleventh order in period 76, it uses the first
$\min\{n,75\}$ periods.

\begin{proposition}\label{prop:prefix}
Under Assumptions~\ref{ass:domain}--\ref{ass:lead}, for any adapted
operating policy sequence in $\Theta$, there are deterministic constants
$c_m>0$ and $C_m<\infty$ such that
\begin{equation}\label{eq:linear-length}
n\ge H_n(\theta)\ge M_n\ge c_m n-C_m,
\qquad \theta\in\Thetaenl.
\end{equation}
\end{proposition}
The proof is given in Appendix~\ref{app:prefix}.

At the end of operating period $n$, run the offline simulator in
Algorithm~\ref{alg:evaluate} for the four coordinate perturbations of the
current policy. For $i=1,2$, set
\begin{align}
\ghat_{n,i}
 &=\frac{\Jhat_n(\theta_n+\delta_ne_i)
                  -\Jhat_n(\theta_n-\delta_ne_i)}{2\delta_n},
\label{eq:fd}\\
\theta_{n+1}&=\Proj(\theta_n-\eta\ghat_n).
\label{eq:update}
\end{align}

Choose a deterministic $n_0\ge2$ with $c_mn_0-C_m\ge1$ and keep the
initial policy until period $n_0$. We use
\begin{equation}\label{eq:radius}
\begin{gathered}
\delta_n=\min\left\{\delta_0,
c_\delta\left(\frac{\log n}{n}\right)^{1/6}\right\},\\
n\ge n_0,\quad c_\delta>0,
\end{gathered}
\end{equation}
and a constant step size $\eta>0$. We call this method simulation-based finite differences (SFD).

\begin{algorithm}[t]
\caption{Online inventory optimization with embedded offline simulation}
\label{alg:online}
\begin{algorithmic}[1]
\Require Initial policy $\theta_1\in\Theta$, initialization period $n_0$,
         perturbation sizes \eqref{eq:radius}, and step size $\eta$.
\State Initialize the physical inventory at $x$ with an empty pipeline.
\For{operating periods $n=1,2,\ldots$}
  \State Operate the physical system for one period under $\theta_n$.
  \State Record $D_n$ and newly revealed actual-order lead times, and
         update the observed order prefix $M_n$.
  \If{$n\ge n_0$}
    \For{$i=1,2$}
      \State Call Algorithm~\ref{alg:evaluate} for
             $\theta_n+\delta_ne_i$ and $\theta_n-\delta_ne_i$
             using $D_{1:n}$ and $L_{1:M_n}$.
      \State Compute $\ghat_{n,i}$ from the two offline cost averages
             by \eqref{eq:fd}.
    \EndFor
    \State Set the next operating policy by the projected update
           \eqref{eq:update}.
  \Else
    \State Set $\theta_{n+1}=\theta_n$.
  \EndIf
\EndFor
\end{algorithmic}
\end{algorithm}

\section{Theoretical Results}
\label{sec:theory}
This section establishes performance guarantees for the proposed algorithm. We first bound the evaluation error uniformly over policies and historical prefixes, so the guarantee also applies to candidates selected from the same data. We then bound SFD’s expected squared stationarity measure and compare it with DFD over the same operating horizon. Throughout, \(c,C>0\) may depend on the model bounds, cost parameters, policy domain, and initial state, but not on the history length, the policy choices, or the realized history.

\subsection{Policy Evaluation Error}
Extend the demand and lead-time sequences
indefinitely and define the untruncated fixed-policy average
\begin{equation}\label{eq:full-average}
A_u(\theta)=\frac1u\sum_{t=1}^u
c_t^\theta(D_1,D_2,\ldots;L_1,L_2,\ldots).
\end{equation}
For deterministic $\theta$, $A_u(\theta)$ has the same distribution as the average cost
of an inventory system run under $\theta$: order times depend only on demand, and the order-indexed
lead-time sequence is i.i.d.\ and independent of demand.

\begin{lemma}\label{lem:fixed}
Under Assumptions~\ref{ass:domain}--\ref{ass:lead}, the limit in
\eqref{eq:objective} exists. Uniformly over fixed policies in $\Thetaenl$
and reachable initial demand states, for $u\ge1$ and $z\ge0$,
\begin{equation}\label{eq:pointwise}
\begin{gathered}
\left|\E A_u(\theta)-J(\theta)\right|\le\frac Cu,\\
\Prob\left(|A_u(\theta)-J(\theta)|>\frac Cu+z\right)
\le2\exp(-cuz^2).
\end{gathered}
\end{equation}
The same bounds hold for almost every reachable observed history at the
start of a fixed-policy future block, including when the policy is selected
from that history.
\end{lemma}
The proof is given in Appendix~\ref{app:fixed}.

Lemma~\ref{lem:fixed} bounds the evaluation error for a fixed policy. In SFD, the candidate policy is selected from the same record used to evaluate it, and the length of usable history can vary across candidates. Before period $H_n(\theta)$, a candidate places at most $M_n$ orders, so its simulated costs coincide with those on the extended sequences and $\Jhat_n(\theta)=A_{H_n(\theta)}(\theta)$. By Proposition~\ref{prop:prefix}, $c_mn/2\le H_n(\theta)\le n$ for all $\theta\in\Thetaenl$ once $n$ is large. We therefore need a bound that holds simultaneously over policies and prefix lengths $u$ of order $n$, which Theorem~\ref{thm:uniform} provides.

\begin{theorem}[Uniformity over policies and historical prefixes]
\label{thm:uniform}
Under Assumptions~\ref{ass:domain}--\ref{ass:lead}, for each fixed
$a\in(0,1]$ there is $C_a<\infty$ such that
\begin{equation}\label{eq:uniform-prefix}
\begin{aligned}
&\E\left[\sup_{\theta\in\Thetaenl}
\max_{\lceil an\rceil\le u\le n}
|A_u(\theta)-J(\theta)|^2\right]\\
&\qquad\le C_a\frac{\log n}{n},\qquad n\ge2.
\end{aligned}
\end{equation}
Consequently, taking $a=c_m/2$, for all sufficiently large $n$,
\begin{equation}\label{eq:uniform-stopped}
\E\left[\sup_{\theta\in\Thetaenl}
|\Jhat_n(\theta)-J(\theta)|^2\right]
\le C\frac{\log n}{n}.
\end{equation}
\end{theorem}

The proof is given in Appendix~\ref{app:uniform}.

\subsection{Convergence Analysis}
Define the projected gradient mapping at step size $\eta$ by
\begin{equation}\label{eq:mapping}
\Gmap(\theta)=\frac1\eta
\left\{\theta-\Proj\bigl(\theta-\eta\nabla J(\theta)\bigr)\right\}.
\end{equation}
The mapping $\Gmap$ vanishes exactly at the first-order stationary points of $J$ over $\Theta$. We call $\E\|\Gmap(\theta)\|^2$ the expected squared stationarity measure. SFD estimates the gradient by central differences of the offline cost estimates \(\Jhat_n\). Theorem~\ref{thm:uniform} bounds the errors of these cost estimates uniformly over policies, and Theorem~\ref{thm:gradient} then bounds the resulting mean-squared gradient error. Its two terms are the simulator estimation error, which grows as the perturbation shrinks, and the squared bias of the central difference.

\begin{theorem}\label{thm:gradient}
Under Assumptions~\ref{ass:domain}--\ref{ass:smooth}, for any
$\mathcal F_n$-measurable $\theta_n\in\Theta$ and deterministic
$0<\delta_n\le\delta_0$,
\begin{equation}\label{eq:gradient-error}
\E\|\ghat_n-\nabla J(\theta_n)\|^2
\le C\left\{\frac{\log n}{n\delta_n^2}+\delta_n^4\right\}
\end{equation}
for all sufficiently large $n$. With \eqref{eq:radius}, the bound is
$O((\log n/n)^{2/3})$.
\end{theorem}

Proposition~\ref{prop:descent} converts gradient errors into a bound on the average expected squared stationarity measure of the iterates. It applies to any projected gradient method with errors $\zeta_k$, so it does not depend on how the gradient is estimated.

\begin{proposition}\label{prop:descent}
Let $J$ have an $L_J$-Lipschitz gradient and be bounded below on $\Theta$.
For $\theta_{k+1}=\Proj(\theta_k-\eta g_k)$ with
$0<\eta\le L_J^{-1}$, write $\zeta_k=g_k-\nabla J(\theta_k)$. Then
\begin{equation}\label{eq:descent}
\begin{aligned}
\frac1N\sum_{k=1}^N\E\|\Gmap(\theta_k)\|^2
&\le\frac{8\{\E J(\theta_1)-\inf_\Theta J\}}{\eta N}\\
&\quad+\frac{10}{N}\sum_{k=1}^N\E\|\zeta_k\|^2.
\end{aligned}
\end{equation}
\end{proposition}

Substituting the gradient error bound of Theorem~\ref{thm:gradient} into Proposition~\ref{prop:descent} gives the convergence rate of SFD.

\begin{theorem}[Convergence of SFD]\label{thm:rate}
Under Assumptions~\ref{ass:domain}--\ref{ass:smooth}, run SFD with
\eqref{eq:radius} and $0<\eta\le L_J^{-1}$. There are $T-n_0+1$ updates
through period $T\ge n_0$. If $\hat n_T$ is sampled uniformly from
$\{n_0,\ldots,T\}$ independently of the operational data, then
\begin{equation}\label{eq:sim-rate}
\begin{aligned}
\min_{n_0\le n\le T}\E\|\Gmap(\theta_n)\|^2
&\le\E\|\Gmap(\theta_{\hat n_T})\|^2\\
&\le C\left(\frac{\log T}{T}\right)^{2/3}.
\end{aligned}
\end{equation}
\end{theorem}
Theorem~\ref{thm:gradient}, Proposition~\ref{prop:descent}, and
Theorem~\ref{thm:rate} are proved in Appendices~\ref{app:gradient},
\ref{app:descent}, and~\ref{app:rate}, respectively.

\subsection{Comparison with Deployment-Based Evaluation}
\label{subsec:future}
We use DFD as a benchmark to assess the benefit of offline candidate evaluation. Like SFD, DFD uses central differences followed by a projected policy update. To estimate each perturbed policy’s cost, however, DFD runs that policy in the physical system for a block of \(B\) new periods. At
update $k$, it runs $\psi_k+\delta e_1$, $\psi_k-\delta e_1$,
$\psi_k+\delta e_2$, and $\psi_k-\delta e_2$ in that order, with
inventory and unreceived orders carried across blocks. Each update therefore uses
$4B$ periods, so longer blocks give more accurate differences but allow
fewer updates.
Choosing $B$ to balance the variance of the block averages against the finite-difference bias yields the DFD rate.

\begin{corollary}\label{cor:future}
Under Assumptions~\ref{ass:domain}--\ref{ass:smooth}, set
\[
\begin{gathered}
N_T=\lfloor T^{2/5}\rfloor,\qquad
B_T=\left\lfloor\frac{T}{4N_T}\right\rfloor,\\
\delta=\min\{\delta_0,c_\delta B_T^{-1/6}\}.
\end{gathered}
\]
For all sufficiently large $T$, DFD completes $N_T$ updates within $T$
periods and satisfies
\begin{equation}\label{eq:future-rate}
\frac1{N_T}\sum_{k=1}^{N_T}\E\|\Gmap(\psi_k)\|^2=O(T^{-2/5}).
\end{equation}
\end{corollary}
The proof is given in Appendix~\ref{app:future}.
Table~\ref{tab:rates} compares the two bounds.

\begin{table}[t]
\centering
\caption{Operating-horizon upper bounds for SFD and DFD.}
\label{tab:rates}
{\begin{tabular}{lcc}
\toprule
Method & Completed updates & Expected squared stationarity measure\\
\midrule
SFD & $T-n_0+1$
   & $O\!\left((\log T/T)^{2/3}\right)$\\
DFD & $N_T=\lfloor T^{2/5}\rfloor$ & $O(T^{-2/5})$\\
\bottomrule
\end{tabular}}
\end{table}

Under convexity, the same error terms bound the objective gap instead of the expected squared stationarity measure.
\begin{corollary}\label{cor:convex}
Under Assumptions~\ref{ass:domain}--\ref{ass:smooth}, suppose $J$ is convex
on $\Theta$ and write $J^\star=\min_{\theta\in\Theta}J(\theta)$. With the
schedules of Theorem~\ref{thm:rate} and Corollary~\ref{cor:future},
\[
\begin{gathered}
\E[J(\theta_{T+1})-J^\star]
 =O\!\left(\left(\frac{\log T}{T}\right)^{1/3}\right),\\
\E[J(\psi_{N_T+1})-J^\star]=O(T^{-1/5}).
\end{gathered}
\]
\end{corollary}
The proof is given in Appendix~\ref{app:convex}.

Appendix~\ref{app:regret} gives cumulative operating regret bounds for
Block-SFD and DFD. Other optimization methods can also use the same offline
simulator to evaluate candidate policies, as in the empirical risk
minimization procedure analyzed there.

\section{Numerical Experiments}
\label{sec:numerical}

We compare DFD with SFD over the same operating horizon. The experiments examine final-policy performance under three demand processes: i.i.d. demand, FGM-dependent demand, and Markov-modulated demand. The latter two settings also include stochastic lead times.

\paragraph{Experimental setup.}
In all three settings, the fixed ordering cost is $K=20$, the holding cost is $h=2$, the backlog cost is $b=10$, and demand is supported on $[1,100]$. The system starts with net inventory $x=30$ and runs for $T=5000$ periods. Following Corollary~\ref{cor:future}, we set the target number of DFD updates to $N_T=\lfloor T^{2/5}\rfloor=30$ and use a fixed block length
\[
    B=\left\lfloor\frac{T}{4N_T}\right\rfloor=41.
\]

 Each DFD update evaluates four perturbed policies over $B$ periods. Thus, a complete update uses $4B=164$ periods, and DFD completes 30 updates within the horizon. SFD uses historical observations for its candidate evaluations and requires no additional policy-specific operating blocks.

We conduct ten independent online runs per setting and evaluate every final policy on ten independent test trajectories of 50,000 periods. Within an online run, SFD, DFD, and the approximate oracle share the same test trajectories, so their oracle-relative objective gaps are paired observations. Table~\ref{tab:numerical-results} reports the means and 95\% t-confidence intervals across the ten online runs.

In the i.i.d. setting, demand follows a truncated exponential distribution with scale parameter 10, and orders arrive immediately (\(L_k\equiv0\)). This setting satisfies Assumption~\ref{ass:demand} with \(\kappa=\Lambda=1\). The second setting retains the same marginal demand distribution and introduces serial dependence through the Farlie--Gumbel--Morgenstern (FGM) copula
\[
    \Phi_{\alpha}(u,v)=uv[1+\alpha(1-u)(1-v)],\]
    \[\varphi_{\alpha}(u,v)=1+\alpha(1-2u)(1-2v),
    \quad \alpha=0.9.
\]
We generate the FGM-dependent demand sequence by sequential acceptance–rejection based on the copula density, following the sampling principle of \citet{DaiHuLei2025}. This construction yields a stationary Markov process with the specified marginal distribution. Since $0.1\leq\varphi_{\alpha}\leq1.9$, Remark~\ref{rem:demand} shows that Assumption~\ref{ass:demand} holds with $\kappa=0.1$ and $\Lambda=1.9$.

In the Markov-modulated setting, let \(Z_t\in\{\mathrm{low},\mathrm{high}\}\) denote the unobserved environment state in period \(t\). The environment has transition matrix
\[
    P^{\mathrm{env}}
    =\begin{pmatrix}
        0.9&0.1\\
        0.2&0.8
      \end{pmatrix}
\]
and is initialized in its stationary distribution \((2/3,1/3)\). Conditional on \(Z_t\), demand follows a truncated exponential distribution with scale parameter 6 in the low-demand state and 20 in the high-demand state. In both dependent-demand settings, order lead times take values 1, 2, and 3 with probabilities 0.5, 0.3, and 0.2, respectively, and are revealed upon delivery.

\begin{table}[t]
\centering
\caption{Performance comparison for the settings with fixed ordering cost $K=20$.}
\label{tab:numerical-results}
{\resizebox{\textwidth}{!}{%
\begin{tabular}{llccc}
\toprule
Demand and lead-time setting & Method & Reported $(s,S)$
& Test objective & $\bar J-\bar J_{\mathrm{oracle}}$ \\
\midrule
i.i.d., $L_k\equiv0$
& Approximate oracle & $(10.000,\ 24.500)$
& $47.246\pm0.043$ & -- \\
& DFD & $(11.969\pm0.966,\ 39.355\pm0.661)$
& $53.311\pm0.532$ & $6.065\pm0.506$ \\
& SFD & $(10.036\pm0.174,\ 25.401\pm0.271)$
& $47.280\pm0.044$ & $0.034\pm0.019$ \\
\addlinespace
FGM-dependent, stochastic $L$
& Approximate oracle & $(37.750,\ 54.250)$
& $80.212\pm0.120$ & -- \\
& DFD & $(27.184\pm2.755,\ 51.454\pm2.581)$
& $84.604\pm2.351$ & $4.392\pm2.358$ \\
& SFD & $(36.397\pm1.450,\ 56.633\pm2.579)$
& $80.698\pm0.585$ & $0.487\pm0.647$ \\
\addlinespace
Markov-modulated, stochastic $L$
& Approximate oracle & $(36.250,\ 60.500)$
& $100.414\pm0.192$ & -- \\
& DFD & $(27.001\pm3.093,\ 51.944\pm4.418)$
& $104.884\pm1.609$ & $4.470\pm1.669$ \\
& SFD & $(37.935\pm1.389,\ 60.091\pm2.127)$
& $100.662\pm0.215$ & $0.248\pm0.182$ \\
\bottomrule
\end{tabular}%
}}
\par\smallskip
{\footnotesize\raggedright \emph{Note.} Reported values are means with 95\% confidence-interval half-widths over ten independent online runs.\par}
\end{table}

\paragraph{Results.}
We report the estimated long-run average cost $\bar J$ and the paired difference $\bar J-\bar J_{\mathrm{oracle}}$. SFD has a lower mean oracle-relative gap than DFD in all three settings (Table~\ref{tab:numerical-results}). With i.i.d. demand and immediate replenishment, its mean gap is 0.034, compared with 6.065 for DFD. The corresponding gaps are 0.487 and 4.392 under FGM-dependent demand, and 0.248 and 4.470 under Markov-modulated demand. SFD's advantage in final-policy cost therefore holds under both forms of demand dependence. In both dependent-demand settings, DFD's mean policy thresholds lie below the approximate oracle's, whereas SFD reaches policies with smaller mean cost gaps. The 95\% confidence-intervals for SFD's gaps are smaller in all three settings.

\begin{figure}[htbp]
\centering
\caption{Policy-parameter and objective trajectories under i.i.d. demand (\(L_k\equiv0\)).}
\label{fig:numerical-iid}
\includegraphics[width=\textwidth,height=\textheight,keepaspectratio]{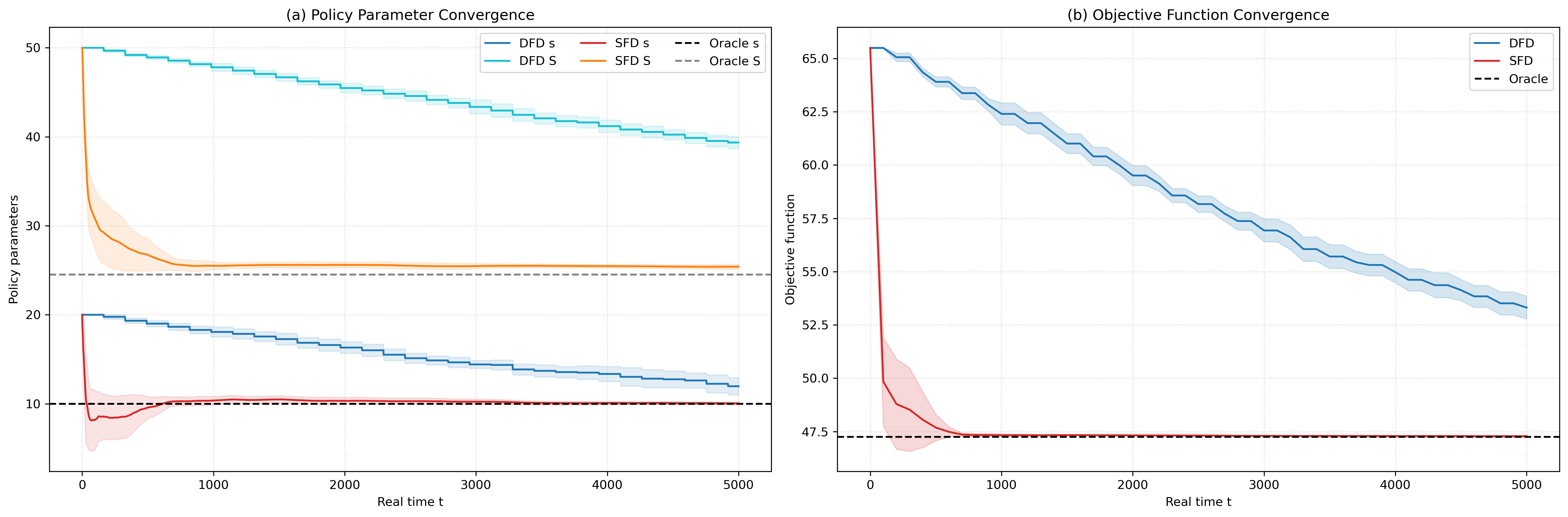}
\end{figure}

\begin{figure}[htbp]
\centering
\caption{Policy-parameter and objective trajectories under FGM-dependent demand and stochastic lead times.}
\label{fig:numerical-fgm}
\includegraphics[width=\textwidth,height=\textheight,keepaspectratio]{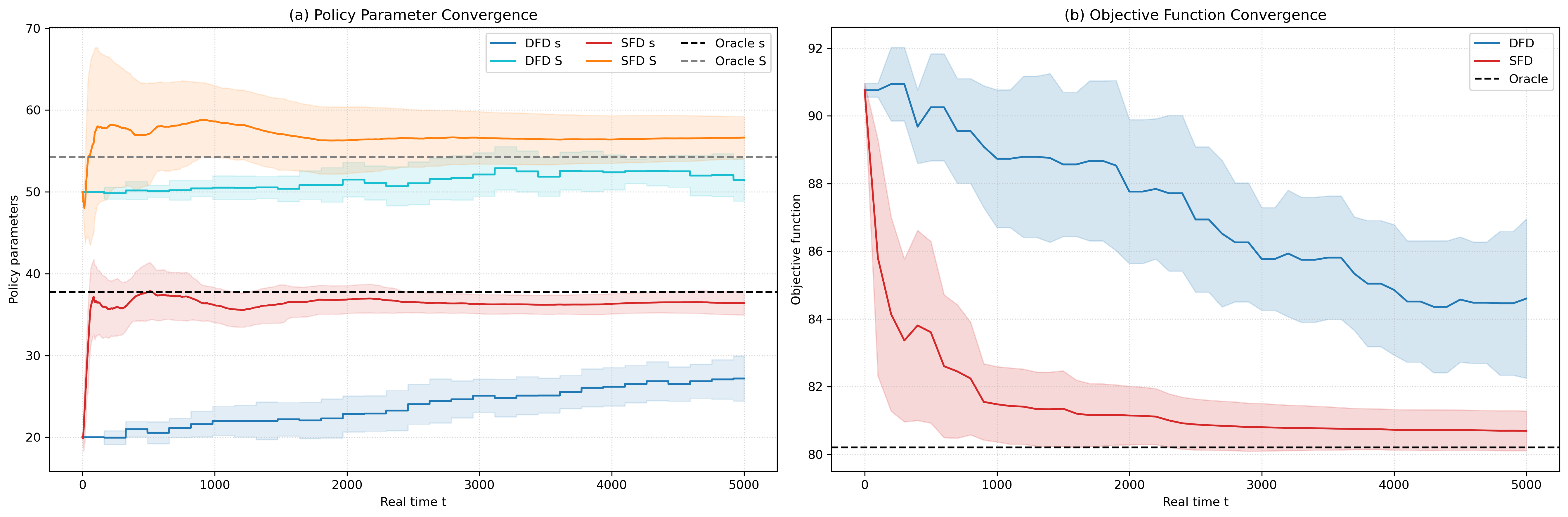}
\end{figure}

\begin{figure}[htbp]
\centering
\caption{Policy-parameter and objective trajectories under Markov-modulated demand and stochastic lead times.}
\label{fig:numerical-markov}
\includegraphics[width=\textwidth,height=\textheight,keepaspectratio]{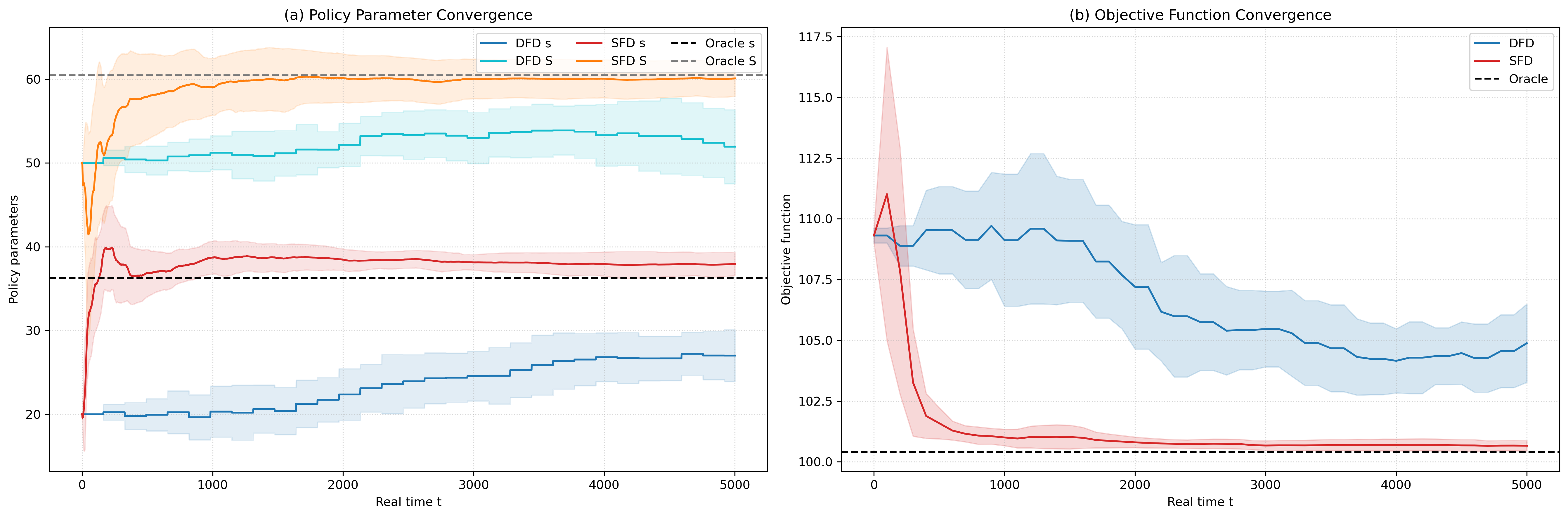}
\end{figure}

The fixed horizon shows how the two methods use operating time (Figures~\ref{fig:numerical-iid}--\ref{fig:numerical-markov}). With $B=41$, DFD completes 30 updates by period 5000, whereas SFD updates every period without deploying any candidate policy. These more frequent updates are consistent with SFD's smaller final gaps. Although SFD's policy parameters vary more across runs under dependent demand than under i.i.d. demand, its average costs remain close to the oracle cost.
 
\section{Conclusion}
\label{sec:discussion}
We study online inventory optimization in which the operating record reveals costs only for the deployed policy, while gradient-based updates need costs of policies never implemented. We evaluate such policies offline by feeding recorded demands and lead times into the known inventory dynamics, assigning lead times in order of placement. The method requires neither distribution estimation nor deployment of candidate policies for evaluation.

For a backlogged $(s,S)$ system with Markov demand satisfying uniform transition-density bounds, the mean-squared evaluation error is $O(\log n/n)$ uniformly over policies, so the bound also covers candidates chosen from the same history. With a smooth objective, SFD attains an expected squared stationarity measure of $O\!\left((\log T/T)^{2/3}\right)$, compared with $O(T^{-2/5})$ for DFD. In the experiments, SFD approaches the approximate oracle faster than DFD and ends with smaller and less variable objective gaps.

The approach applies whenever exogenous inputs are observed and the dynamics are known. Extensions include censored demand, nonstationary or policy-dependent inputs, more complex replenishment systems, higher-dimensional policy classes, and misspecified dynamics.

\bibliographystyle{plainnat}
\bibliography{references}

\clearpage
\appendix
\numberwithin{equation}{section}
\numberwithin{lemma}{section}
\numberwithin{proposition}{section}
\numberwithin{theorem}{section}
\numberwithin{corollary}{section}
\section{Proof of Proposition~\ref{prop:prefix}}
\label{app:prefix}
Put $s_-=\min_\Theta s$, $S_+=\max_\Theta S$,
\[
t_x=1+\left\lceil\frac{(x-s_-)^+}{d_{\min}}\right\rceil,\qquad
\ell_\Theta=\max\left\{1,\left\lceil\frac{S_+-s_-}{d_{\min}}\right\rceil\right\}.
\]
By \eqref{eq:position}, the first actual order occurs by $t_x$. After an
order the position is at most $S_+$ and falls by at least $d_{\min}$ in
each period without an order, so every later interorder interval is at
most $\ell_\Theta$. Orders placed by $n-\bar L$ have arrived by $n$, hence
$M_n\ge1+\lfloor(n-\bar L-t_x)/\ell_\Theta\rfloor$ when $n-\bar L\ge t_x$. This
gives $M_n\ge c_mn-C_m$. A candidate places at most one order per period,
so $\tau_{M_n+1}^\theta\ge M_n+1$ and $H_n(\theta)\ge M_n$. Finally
$M_n\le n$ and $H_n(\theta)\le n$ by definition.

\section{Proof of Lemma~\ref{lem:fixed}}
\label{app:fixed}
\subsection{Uniform State Bounds}
Consider a compact collection of policies with $s\ge s_-$, $S\le S_+$,
and positive minimum gap. Under any adapted sequence from this
collection, \eqref{eq:position} gives
\[
\min\{x,s_- -d_{\max},\min S-d_{\max}\}
\le X_t\le\max\{x,S_+\},
\]
since an order leaves $S_t-D_t$ and a nonorder leaves
$X_t-D_t>s_t-d_{\max}$. Hence order quantities are bounded, at most
$\bar L+1$ orders are unreceived, and net inventory and one-period cost
are bounded by constants $Q_*$ and $c_*$.

For a future block starting at $t_0$, the start and the policy are
determined by observations through $t_0-1$. Let $N_{t_0}$ be the number
of orders placed before $t_0$, and let $\mathcal H_{t_0}^+$ be the
block-start history enlarged by the latent lead times of unreceived
orders. It contains $t_0$, the selected policy, the initial physical
state, and demands through $t_0-1$. For an offline evaluation, take
$t_0=1$ and let $\mathcal H_1^+$ contain only the initialization and the
policy.

Let $\mathcal E$ be generated by the full demand path and any independent
policy randomization, and put
$\mathcal I_m=\mathcal E\vee\sigma(L_1,\ldots,L_m)$.
The decision to place order $m+1$ does not use its own lead time, so
$\{N_{t_0}\le m\}\in\mathcal I_m$ and $N_{t_0}$ is a stopping index for
$(\mathcal I_m)$. As the lead times are i.i.d.\ and independent of
$\mathcal E$, the unused tail $(L_{N_{t_0}+k})_{k\ge1}$ has distribution
$G^{\otimes\infty}$ and is independent of
$\mathcal I_{N_{t_0}}\supseteq\mathcal H_{t_0}^+$. Hence, given
$\mathcal H_{t_0}^+$, the unused lead times are i.i.d.\ $G$ and independent
of future demand, which by the Markov property evolves under $P$ from
$D_{t_0-1}$ (from $F$ if $t_0=1$).

\subsection{Embedded Demand Chain}
Fix $\theta=(s,S)$ on a block, extended indefinitely, and put $q=S-s$
and $q_{\max}=\max_{\Thetaenl}(S-s)<\infty$.
Let $\rho_0<\rho_1<\cdots$ be its order epochs, with $\rho_0$ the first in
the block. Then $\rho_0-t_0\le\bar t$ for a deterministic $\bar t$, uniformly
over reachable initial states. After each order the position is $S$, so
\begin{align}
\rho_{j+1}&=\inf\left\{t\ge\rho_j+1:
                   \sum_{u=\rho_j}^{t-1}D_u\ge q\right\},
\label{app:cycle-epoch}\\
\ell_j:=\rho_{j+1}-\rho_j&\in\{1,\ldots,\bar\ell\},
\label{app:cycle-length}\\
\bar\ell&:=\max\{1,\lceil q_{\max}/d_{\min}\rceil\},\nonumber\\
Q_{\rho_{j+1}}&=\sum_{u=\rho_j}^{\rho_{j+1}-1}D_u.
\label{app:cycle-quantity}
\end{align}

The order decision at $t$ precedes $D_t$ and the new lead time. Set
$\chi_j=D_{\rho_j}$. By the Markov property and the reset to $S$,
$(\chi_j)$ is a Markov chain on $\mathbb D$ with kernel $P_q^o$. Since
$\{\ell_0=m\}\in\sigma(D_{\rho_0},\ldots,D_{\rho_0+m-1})$,
\eqref{eq:demand-transition} gives, for measurable $A\subseteq\mathbb D$,
\begin{equation}\label{app:minorization}
\begin{aligned}
P_q^o(\xi,A)
&=\sum_{m=1}^{\bar\ell}
\E\left[\ind{\ell_0=m}
P(D_{\rho_0+m-1},A)\mid\chi_0=\xi\right]\\
&\ge\kappa F(A).
\end{aligned}
\end{equation}
Write $P_q^o(\xi,\cdot)=\kappa F(\cdot)+(1-\kappa)\widetilde P_q(\xi,\cdot)$ and couple
two copies, indexed by order number, through a common $F$-draw with
probability $\kappa$ at each step. Their meeting index $k_\star$ satisfies
\begin{equation}\label{app:base-coupling}
\sup_{q,\xi,\xi'}\Prob_{\xi,\xi'}(k_\star>k)\le(1-\kappa)^k.
\end{equation}

\subsection{Augmented Cycle Chain}
Let $V_j$ be the lead time of the order at $\rho_j$ and
$\mathcal C_j=(\chi_j,\ell_j,D_{\rho_j:\rho_{j+1}-1},V_j)$. Given $\chi_j$,
$(\mathcal C_j,\chi_{j+1})$ has distribution $P_q^{\mathcal C}(\chi_j,d\mathfrak c,d\xi')$,
independent of earlier marks, on the space
\[
\bigsqcup_{m=1}^{\bar\ell}
\left(\mathbb D\times\{m\}\times
[d_{\min},d_{\max}]^m\times\{0,\ldots,\bar L\}\right),
\]
where component $m$ is cut out by
$\sum_{u=1}^{m-1}d_u<q\le\sum_{u=1}^m d_u$. Its demand-state marginal
is $P_q^o$.

Let $w=\bar L+2$. By $\rho_w$, which is at most $\bar t+w\bar\ell$ periods after
$t_0$, all inherited orders and the order at $\rho_0$ have arrived.
Afterwards every unreceived order was placed within the last $\bar L$
periods, and by \eqref{app:cycle-quantity} its quantity is the demand of
its preceding cycle. Inventory position, unreceived quantities, delivery
dates, and the cycle reward are therefore functions of $S$, the current
mark, and the previous $w$ marks. Define
\[
\Gamma_k=(\chi_{w+k},\mathcal C_k,\ldots,\mathcal C_{w+k-1}),
\qquad k\ge0,
\]
with kernel $P_q^\Gamma$ that shifts the window and appends a draw from
$P_q^{\mathcal C}$. Couple two copies by coupling their demand states as in
\eqref{app:base-coupling}, drawing marks from the conditional distributions given
the endpoints before meeting and identical marks afterwards. The windows
agree $w$ shifts after meeting, so the coupling fails after $k>w$ shifts
with probability at most $(1-\kappa)^{k-w}$. Hence $\Gamma$ has a unique
invariant distribution $\pi_q$, induced by the stationary marked base chain, and
\begin{equation}\label{app:uniform-mixing}
\sup_q\sup_\gamma
\|(P_q^\Gamma)^k(\gamma,\cdot)-\pi_q\|_{\TV}
\le C\beta^k,\qquad 0<\beta<1,
\end{equation}
over admissible rolling states, uniformly on the policy collection.

\subsection{Average Cost and Poisson Equation}
Let $W_k$ and $\lambda_k$ be the reward and duration of the cycle starting at
$\rho_{w+k}$, so $1\le\lambda_k\le\bar\ell$ and $0\le W_k\le c_*\bar\ell$. With $j=w+k$, let
\begin{equation}\label{app:cycle-filtration}
\mathcal K_k=\mathcal H_{t_0}^+\vee
\sigma\!\left(\rho_0,\ldots,\rho_j,
               D_{t_0:\rho_j},V_0,\ldots,V_{j-1}\right),
\qquad k\ge0.
\end{equation}
Thus $\chi_j\in\mathcal K_k$, whereas $V_j$ and demands after $\rho_j$
enter at the next transition. Moreover $\Gamma_k\in\mathcal K_k$ and
$(W_k,\lambda_k,\Gamma_{k+1})\in\mathcal K_{k+1}$. With
$r_\theta(\gamma)=\E(W_k\mid\Gamma_k=\gamma)$ and
$\lambda_q(\gamma)=\E(\lambda_k\mid\Gamma_k=\gamma)$, the Markov property at order
epochs and the independence of unused lead times give
\begin{equation}\label{app:cycle-conditional}
\begin{gathered}
\E(W_k\mid\mathcal K_k)=r_\theta(\Gamma_k),\qquad
\E(\lambda_k\mid\mathcal K_k)=\lambda_q(\Gamma_k),\\
\E\!\left[\phi(\Gamma_{k+1})\mid\mathcal K_k\right]
  =(P_q^\Gamma\phi)(\Gamma_k)
\end{gathered}
\end{equation}
for bounded Borel $\phi$. By \eqref{app:uniform-mixing}, the averages
of $r_\theta(\Gamma_k)$ and $\lambda_q(\Gamma_k)$ converge almost surely to
$\pi_qr_\theta$ and $\pi_q\lambda_q$, and by Azuma's inequality and
Borel--Cantelli the bounded martingale differences
$W_k-r_\theta(\Gamma_k)$ and $\lambda_k-\lambda_q(\Gamma_k)$ have vanishing averages.
Since $\lambda_k\ge1$ and the incomplete initial and terminal segments are
bounded, the per-period average converges almost surely and in
expectation to
\begin{equation}\label{app:ratio}
J(\theta)=\frac{\pi_q r_\theta}{\pi_q \lambda_q}.
\end{equation}
This proves existence of the limit in \eqref{eq:objective} and its
independence of the initial demand state, inventory level, and bounded
pipeline.

Let $g_\theta=r_\theta-J(\theta)\lambda_q$, so $\pi_qg_\theta=0$ and, by
\eqref{app:uniform-mixing},
$\|(P_q^\Gamma)^jg_\theta\|_\infty\le2C\beta^j\|g_\theta\|_\infty$.
Hence
\begin{equation}\label{app:poisson}
\begin{gathered}
\bar g_\theta=\sum_{j=0}^\infty(P_q^\Gamma)^j g_\theta,
\qquad \bar g_\theta-P_q^\Gamma \bar g_\theta=g_\theta,\\
\sup_\theta\|\bar g_\theta\|_\infty<\infty.
\end{gathered}
\end{equation}

Put $\widetilde W_k=W_k-J(\theta)\lambda_k$ and
\begin{align}
\Delta\mathcal M_{k+1}
 &=\widetilde W_k-g_\theta(\Gamma_k)
       +\bar g_\theta(\Gamma_{k+1})
       -(P_q^\Gamma \bar g_\theta)(\Gamma_k),\label{app:martingale}\\
\sum_{k=0}^{N-1}\widetilde W_k
 &=\mathcal M_N+\bar g_\theta(\Gamma_0)-\bar g_\theta(\Gamma_N),
\label{app:decomposition}\\
\mathcal M_N&=\sum_{k=0}^{N-1}\Delta\mathcal M_{k+1}.\nonumber
\end{align}
By \eqref{app:cycle-conditional}, $(\mathcal M_N,\mathcal K_N)$ is a
martingale, and $|\Delta\mathcal M_{k+1}|\le c_{\mathcal M}$ for a deterministic
$c_{\mathcal M}$.

\subsection{Concentration over Periods}
Consider periods $t_0,\ldots,t_0+u-1$ with $u\ge\bar t+w\bar\ell+1$. Then
$\bar u=t_0+u-\rho_w\in[1,u]$ is $\mathcal K_0$-measurable. Let
$\Sigma_j=\sum_{k=0}^{j-1}\lambda_k$ and $\nu=\inf\{j\ge1:\Sigma_j>\bar u\}$. Since
$\Sigma_j\in\mathcal K_j$, $\nu$ is a $(\mathcal K_j)$-stopping time with
$\nu\le\bar u+1\le u+1$ and $0<\Sigma_\nu-\bar u\le\bar\ell$. The first $\nu$ cycles thus
overshoot the block endpoint by at most $\bar\ell$ periods, and
\eqref{app:decomposition} gives
\begin{equation}\label{app:calendar-martingale}
\sum_{t=t_0}^{t_0+u-1}(c_t^\theta-J(\theta))=\mathcal M_\nu+\Delta_u,
\qquad |\Delta_u|\le C,
\end{equation}
where $\Delta_u$ collects the initial segment, the overshoot, and the two
Poisson terms. Optional stopping gives
$\E(\mathcal M_\nu\mid\mathcal K_0)=0$, and the Azuma--Hoeffding
inequality for the martingale stopped at $\nu\le u+1$ gives
\[
\Prob(|\mathcal M_\nu|>z\mid\mathcal K_0)
\le2\exp\left\{-\frac{z^2}{2c_{\mathcal M}^2(u+1)}\right\}.
\]
With \eqref{app:calendar-martingale} this proves \eqref{eq:pointwise},
with small $u$ absorbed into $C$. The tower property passes to the
observed block-start history.

\section{Proof of Theorem~\ref{thm:uniform}}
\label{app:uniform}
\subsection{Threshold Representation and Anti-Concentration}
\begin{lemma}
\label{app:lem:bridge}
Under Assumption~\ref{ass:demand}, for every $n$ and $1\le j\le n$, the
conditional distribution of $D_j$ given the other demands in $D_{1:n}$ has, almost
surely, a density bounded by
\begin{equation}\label{app:bridge-bound}
B_{\rm br}:=\bar f\max\{\Lambda,\Lambda^2/\kappa\}.
\end{equation}
\end{lemma}
\begin{proof}
Let $\omega(d,y)=p(y\mid d)/f(y)$, with $\omega=1$ where $f(y)=0$. Then
$\kappa\le \omega\le\Lambda$ a.e.\ and $P(d,dy)=\omega(d,y)F(dy)$. For $1<j<n$, the conditional density of $D_j$
with respect to $F$ is
\[
\frac{\omega(D_{j-1},z)\omega(z,D_{j+1})}
{\int \omega(D_{j-1},u)\omega(u,D_{j+1})F(du)},
\]
whose numerator is at most $\Lambda^2$ and denominator at least
$\kappa\int \omega(D_{j-1},u)F(du)=\kappa$. For $j=1$ and $j=n$ it is
$\omega(z,D_2)$ and $\omega(D_{n-1},z)$, both at most $\Lambda$. Multiply by
$f\le\bar f$.
\end{proof}

For an evaluation initialized at $x$, set $v=x-s$ and $q=S-s$. The first order
occurs at the first $t$ with $\sum_{u=1}^{t-1}D_u\ge v$, and after an
order at $t'$ the next occurs at the first $t>t'$ with
$\sum_{u=t'}^{t-1}D_u\ge q$. Every comparison determining order epochs
through $n$ therefore compares $v$ or $q$ with an element of the
policy-independent set
\begin{equation}\label{app:thresholds}
\mathcal V_n=\{0\}\cup
\left\{\sum_{t=i}^jD_t:1\le i\le j\le n\right\}.
\end{equation}

\begin{lemma}\label{app:lem:separation}
For $\varepsilon>0$, the probability that the sums over two distinct
intervals in \eqref{app:thresholds}, or one such sum and zero, differ by
at most $4\varepsilon$ is at most $Cn^4\varepsilon$.
\end{lemma}
\begin{proof}
For distinct intervals $U_1,U_2$, possibly $U_2=\emptyset$, condition on all
demands except one indexed in $U_1\triangle U_2$. Then
$\sum_{U_1}D_t-\sum_{U_2}D_t$ is a constant plus or minus that demand, so
Lemma~\ref{app:lem:bridge} bounds the probability by
$8B_{\rm br}\varepsilon$. Sum over $O(n^4)$ pairs.
\end{proof}

Fix a compact rectangle $\mathcal R$ in $(v,q)$ coordinates containing
the image of $\Thetaenl$ in its interior and with $q$ bounded below by a
positive constant. Policies in $\mathcal R$ satisfy the bounds of
Appendix~\ref{app:fixed} with possibly larger constants.

\begin{lemma}
\label{app:lem:pattern}
Suppose two policies in $\mathcal R$ generate identical order epochs
through $n$ on a fixed demand path and receive the same lead times by
order number. Then for $1\le u\le n$,
\begin{equation}\label{app:pattern-lipschitz}
|A_u(\theta)-A_u(\theta')|
\le\max\{h,b\}|S-S'|.
\end{equation}
\end{lemma}
\begin{proof}
The first order quantities differ by $S-S'$ and later ones are cycle
demand sums, hence equal. Matched orders have equal lead times, so net
inventories differ by $0$ before the first delivery and by $S-S'$
afterwards, while fixed ordering costs coincide.
\end{proof}

\subsection{Continuity of the Average Cost}
\begin{lemma}\label{app:lem:modulus}
There is $C$ such that for $\theta,\theta'\in\mathcal R$ with
$0<r:=\|\theta-\theta'\|_\infty\le1$ in $(s,S)$ coordinates,
\begin{equation}\label{app:modulus}
|J(\theta)-J(\theta')|\le Cr^{1/3}.
\end{equation}
\end{lemma}
\begin{proof}
Initialize both systems at $x_\dagger$ below every reorder point in
$\mathcal R$, so every policy orders in period 1. By
Appendix~\ref{app:fixed}, this does not change $J$. Use common demands
and lead times. Until the order patterns first differ the systems share
their last order epoch, so a first difference requires a
consecutive-demand sum to lie between $q$ and $q'$, where
$|q-q'|\le2r$. Each such sum has density at most $B_{\rm br}$ by
Lemma~\ref{app:lem:bridge}, so the patterns differ by period $N$ with
probability at most $CN^2r$. Lemma~\ref{app:lem:pattern} on the
complement, bounded costs on this event, and the $C/N$ bias bound of
Lemma~\ref{lem:fixed} give
$|J(\theta)-J(\theta')|\le C/N+Cr+CN^2r$. Take $N=\lceil r^{-1/3}\rceil$.
\end{proof}

\subsection{Policy Discretization}
For $n\ge2$ let $\varepsilon_n=n^{-10}$, and let $\mathcal Q_n$ be the
points of the square lattice of mesh $\varepsilon_n$ in $\mathcal R$,
mapped to $(s,S)$ coordinates. Then
\begin{equation}\label{app:grid-size}
|\mathcal Q_n|\le C\varepsilon_n^{-2}=Cn^{20}.
\end{equation}
Let $\mathcal B_n$ be the event of Lemma~\ref{app:lem:separation} with
$\varepsilon=\varepsilon_n$. On $\mathcal B_n^c$, distinct elements of
$\mathcal V_n$ are more than $4\varepsilon_n$ apart, and they partition
$\R$ into intervals $(z_1,z_2]$, plus unbounded end intervals, on each of
which every comparison ``sum $\ge$ threshold'' has a constant truth
value. Each coordinate $v$ or $q$ of a policy in $\Thetaenl$ therefore
has a lattice coordinate in the same interval within distance
$2\varepsilon_n$, chosen on the side away from the nearer endpoint. For
large $n$, it lies in $\mathcal R$. Choosing $v$ and $q$ separately gives
$\theta'\in\mathcal Q_n$ with
\begin{equation}\label{app:representative}
\begin{gathered}
\|\theta-\theta'\|_\infty\le4\varepsilon_n\\
\text{and identical order epochs through period }n.
\end{gathered}
\end{equation}
By
Lemmas~\ref{app:lem:pattern} and~\ref{app:lem:modulus}, on
$\mathcal B_n^c$ and for all $u\le n$,
\begin{equation}\label{app:grid-approx}
|A_u(\theta)-J(\theta)|
\le |A_u(\theta')-J(\theta')|+C\varepsilon_n^{1/3}.
\end{equation}

\subsection{Uniform Concentration}
Fix $a\in(0,1]$ and let
\[
\Upsilon_n=\max_{\theta'\in\mathcal Q_n}
\max_{\lceil an\rceil\le u\le n}|A_u(\theta')-J(\theta')|.
\]
Lemma~\ref{lem:fixed} holds uniformly on $\mathcal R$, since its proof
uses only bounded parameters and a positive minimum gap. A union bound
gives
\begin{equation}\label{app:grid-tail}
\Prob\left(\Upsilon_n>\frac{C}{an}+z\right)
\le\min\{1,Cn^{21}\exp(-can z^2)\},\qquad z\ge0,
\end{equation}
and integrating the tail of $\{(\Upsilon_n-C/(an))^+\}^2$, split at
$C_a\log n/n$, gives
\begin{equation}\label{app:grid-second}
\E \Upsilon_n^2\le C_a\frac{\log n}n.
\end{equation}
On $\mathcal B_n^c$ the required supremum is at most
$\Upsilon_n+C\varepsilon_n^{1/3}$ by \eqref{app:grid-approx}. On $\mathcal B_n$
everything is bounded, and $\Prob(\mathcal B_n)\le Cn^4\varepsilon_n
=Cn^{-6}$. Hence
\[
\begin{aligned}
&\E\left[\sup_{\theta\in\Thetaenl}
\max_{\lceil an\rceil\le u\le n}|A_u(\theta)-J(\theta)|^2\right]\\
&\quad\le 2\E \Upsilon_n^2+C\varepsilon_n^{2/3}+C\Prob(\mathcal B_n)
\le C_a\frac{\log n}n,
\end{aligned}
\]
with small $n$ absorbed into $C_a$. This proves \eqref{eq:uniform-prefix}.

By Proposition~\ref{prop:prefix}, for large $n$ every $H_n(\theta)$ lies
in $[\lceil an\rceil,n]$ for a fixed $a>0$, and
$\Jhat_n(\theta)=A_{H_n(\theta)}(\theta)$ pathwise. This gives
\eqref{eq:uniform-stopped}.

\section{Proof of Theorem~\ref{thm:gradient}}
\label{app:gradient}
For $\delta\le\delta_0$, let
\[
\begin{aligned}
g_{\delta,i}(\theta)
&=\frac{J(\theta+\delta e_i)-J(\theta-\delta e_i)}{2\delta}\\
&=\frac1{2\delta}\int_{-\delta}^{\delta}
\partial_iJ(\theta+u e_i)\,du.
\end{aligned}
\]
Since
$|\partial_iJ(\theta+u e_i)-\partial_iJ(\theta)-u\partial_{ii}J(\theta)|
\le L_Hu^2/2$ and the linear term integrates to zero,
$|g_{\delta,i}(\theta)-\partial_iJ(\theta)|\le L_H\delta^2/6$ on
$\Theta$. With $\mathrm{err}_n=\Jhat_n-J$,
\begin{align*}
&\E|\ghat_{n,i}-g_{\delta_n,i}(\theta_n)|^2\\
&\quad=\frac1{4\delta_n^2}\E
 |\mathrm{err}_n(\theta_n+\delta_ne_i)-\mathrm{err}_n(\theta_n-\delta_ne_i)|^2\\
&\quad\le\frac1{\delta_n^2}\E\sup_{\vartheta\in\Thetaenl}|\mathrm{err}_n(\vartheta)|^2\\
&\quad\le C\frac{\log n}{n\delta_n^2}
\end{align*}
by Theorem~\ref{thm:uniform}. Summing over coordinates and adding the
squared bias gives \eqref{eq:gradient-error}. For large $n$ the cap in
\eqref{eq:radius} is inactive and $\delta_n\asymp(\log n/n)^{1/6}$
balances the two terms.

\section{Proof of Proposition~\ref{prop:descent}}
\label{app:descent}
Write $g=\nabla J(\theta)+\zeta$, $\tilde\theta=\Proj(\theta-\eta g)$, and
$d=(\theta-\tilde\theta)/\eta$. The projection inequality gives
$\langle g,\tilde\theta-\theta\rangle\le-\eta\|d\|^2$, so smoothness and
$\eta L_J\le1$ give
\[
\begin{aligned}
J(\tilde\theta)
&\le J(\theta)-\eta(1-\eta L_J/2)\|d\|^2+\eta\langle \zeta,d\rangle\\
&\le J(\theta)-\frac\eta4\|d\|^2+\eta\|\zeta\|^2.
\end{aligned}
\]
Nonexpansiveness of $\Proj$ gives $\|\Gmap(\theta)-d\|\le\|\zeta\|$. Hence
\[
\|\Gmap(\theta)\|^2\le2\|d\|^2+2\|\zeta\|^2
\le\frac8\eta\{J(\theta)-J(\tilde\theta)\}+10\|\zeta\|^2
\]
pathwise. Taking expectations and telescoping proves \eqref{eq:descent}.

\section{Proof of Theorem~\ref{thm:rate}}
\label{app:rate}
Proposition~\ref{prop:descent} from $n_0$ with $N=T-n_0+1$, together
with Theorem~\ref{thm:gradient}, gives
\[
\begin{aligned}
\frac1N\sum_{n=n_0}^T\E\|\Gmap(\theta_n)\|^2
&\le\frac CN+\frac C N(\log T)^{2/3}\sum_{n=1}^Tn^{-2/3}\\
&\le C\left(\frac{\log T}T\right)^{2/3},
\end{aligned}
\]
since $\sum_{n\le T}n^{-2/3}\le3T^{1/3}$ and $N\asymp T$. The left side
equals $\E\|\Gmap(\theta_{\hat n_T})\|^2$.

\section{Proof of Corollary~\ref{cor:future}}
\label{app:future}
Each perturbed policy is determined before its block starts, so the
conditional form of Lemma~\ref{lem:fixed} gives, for the block average
$\Jhat_{k,i}^{\pm,\rm DFD}$ of $\psi_k\pm\delta e_i$,
$\E|\Jhat_{k,i}^{\pm,\rm DFD}-J(\psi_k\pm\delta e_i)|^2\le C/B$, uniformly
over inherited states. As in Appendix~\ref{app:gradient},
\begin{equation}\label{eq:future-error}
\E\|g_k^{\rm DFD}-\nabla J(\psi_k)\|^2
\le C\{(B\delta^2)^{-1}+\delta^4\}.
\end{equation}
With $B=B_T$ and $\delta\asymp B_T^{-1/6}$ the error is
$O(B_T^{-2/3})$. Since $4N_TB_T\le T$, $N_T\asymp T^{2/5}$, and
$B_T\asymp T^{3/5}$, Proposition~\ref{prop:descent} gives
\[
\frac1{N_T}\sum_{k=1}^{N_T}\E\|\Gmap(\psi_k)\|^2
\le C(N_T^{-1}+B_T^{-2/3})=O(T^{-2/5}).
\]

\section{Proof of Corollary~\ref{cor:convex}}
\label{app:convex}
Write $\theta_{k+1}=\Proj(\theta_k-\eta\{\nabla J(\theta_k)+\zeta_k\})$, let
$\theta^\star\in\arg\min_\Theta J$, and put $\Delta_\Theta=\operatorname{diam}(\Theta)$.
Convexity, smoothness, and the projection inequality give, for
$\eta\le L_J^{-1}$,
\begin{equation}\label{app:convex-step}
J(\theta_{k+1})-J^\star
\le\frac{\|\theta_k-\theta^\star\|^2-\|\theta_{k+1}-\theta^\star\|^2}{2\eta}
    +\Delta_\Theta\|\zeta_k\|.
\end{equation}
By Appendix~\ref{app:descent}, $J(\theta_{k+1})\le J(\theta_k)+\eta\|\zeta_k\|^2$.
Averaging \eqref{app:convex-step} over the last $m\le N$ updates and
comparing each iterate in this window with $\theta_{N+1}$ gives
\[
\begin{aligned}
\E[J(\theta_{N+1})-J^\star]
&\le\frac{\Delta_\Theta^2}{2\eta m}
 +\frac{\Delta_\Theta}m\sum_{k=N-m+1}^{N}\E\|\zeta_k\|\\
&\quad+\eta\sum_{k=N-m+1}^{N}\E\|\zeta_k\|^2.
\end{aligned}
\]
For SFD, $\E\|\zeta_k\|^2\le C(\log T/T)^{2/3}$ over the last
$m\asymp(T/\log T)^{1/3}$ updates by Theorem~\ref{thm:gradient}, and
Cauchy--Schwarz makes all three terms $O((\log T/T)^{1/3})$. For DFD, $\E\|\zeta_k\|^2\le CB_T^{-2/3}$ by \eqref{eq:future-error}, and
$m\asymp B_T^{1/3}\le N_T$ gives $O(B_T^{-1/3})=O(T^{-1/5})$.

\section{Operating Regret and Empirical Risk Minimization}
\label{app:regret}

Let $J^\star=\min_{\theta\in\Theta}J(\theta)$ and define expected
operating regret by $R_T=\E[\sum_{t=1}^T c_t]-TJ^\star$, where $c_t$ is
the cost incurred by the policy actually deployed in period $t$.
The benchmark is the best fixed policy in $\Theta$. DFD keeps its
update centers in $\Theta$ and requires its perturbations in
$\Thetaenl$ to be deployable. For a $B$-period block starting at $t_0$,
let the fixed policy $\vartheta\in\Thetaenl$ be
$\mathcal F_{t_0-1}$-measurable. Lemma~\ref{lem:fixed} gives
\begin{equation}\label{eq:regret-block}
\E\!\left[\sum_{t\,\text{in block}}(c_t-J^\star)\right]
\le B\,\E[J(\vartheta)-J^\star]+C.
\end{equation}
The constant is uniform over inherited inventory and outstanding orders.
Remark~\ref{rem:bounds} bounds the one-period costs of any such schedule.

\subsection{Finite-Difference Schedules}
Under Assumptions~\ref{ass:domain}--\ref{ass:smooth}, suppose $J$ is
convex on $\Theta$ and fix $0<\eta\le L_J^{-1}$ independently of $T$.
The schedules below satisfy the upper bounds
\[
R_T^{\mathrm{Block\text{-}SFD}}\le C T^{2/3}(\log T)^{1/3},
\qquad R_T^{\mathrm{DFD}}\le C T^{4/5}
\]
for all sufficiently large $T$. For either projected update,
summing \eqref{app:convex-step} over $N$ updates gives
\begin{equation}\label{eq:regret-gap-sum}
\sum_{k=1}^N\E[J(\theta_{k+1})-J^\star]
\le \frac{\Delta_\Theta^2}{2\eta}
  +\Delta_\Theta\sum_{k=1}^N\E\|\zeta_k\|,
\end{equation}
where $\Delta_\Theta$ is the Euclidean diameter of $\Theta$ and
$\zeta_k$ is the gradient estimation error at update $k$.

\paragraph{Block-SFD.}
After the $n_0$ initialization periods, hold each policy fixed for
$m=\lceil T^{1/3}\rceil$ periods, truncating the last block at $T$.
At each full block end $n_j=n_0+jm$ preceding $T$, compute the SFD
estimate from the available history using \eqref{eq:fd} and
\eqref{eq:radius}, then apply \eqref{eq:update}.
There are $K_T=\lceil(T-n_0)/m\rceil$ blocks. Theorem~\ref{thm:gradient}
and Cauchy--Schwarz give
$\E\|\zeta_j\|\le C(\log T)^{1/3}(jm)^{-1/3}$ for $1\le j<K_T$.
The initialization and first block contribute at most $C(n_0+m)$. Applying
\eqref{eq:regret-block} to subsequent blocks, each of length at most $m$,
and using \eqref{eq:regret-gap-sum} yields
\[
R_T^{\mathrm{Block\text{-}SFD}}
\le C\{n_0+m+K_T+(\log T)^{1/3}(mK_T)^{2/3}\},
\]
where $\sum_{j<K_T}j^{-1/3}\le C K_T^{2/3}$. The stated rate follows
from $mK_T\le T+m$ and $K_T=O(T^{2/3})$.

\paragraph{DFD.}
Use $N=N_T$, $B=B_T$, and $\delta$ from
Corollary~\ref{cor:future}. Deploy the last center $\psi_{N+1}$ for
the remaining $T-4NB<4N$ periods. Each update deploys the four
perturbations $\psi_k\pm\delta e_i$ ($i=1,2$) for $B$ periods each.
The smoothness bound for $J(\psi_k\pm\delta e_i)$ cancels the linear
terms when the two signs are added. Thus \eqref{eq:regret-block} bounds
the expected regret of update $k$ by
$4B\,\E[J(\psi_k)-J^\star]+2L_JB\delta^2+4C$.
Bound the first center's gap by a constant, and apply
\eqref{eq:regret-gap-sum} to the later centers.
By \eqref{eq:future-error}, $\E\|\zeta_k\|\le C B^{-1/3}$.
Including the remaining periods gives
\[
R_T^{\mathrm{DFD}}
\le C\{B+N+NB\delta^2+NB^{2/3}\}=O(T^{4/5}),
\]
since $N\asymp T^{2/5}$, $B\asymp T^{3/5}$, and
$\delta\asymp B^{-1/6}$.

\subsection{Empirical Risk Minimization}
The simulator also supports empirical risk minimization (ERM). At each
update, we evaluate candidate policies using the same recorded demands,
revealed lead times, and estimator~\eqref{eq:sim-estimator}, then select
a policy with the lowest estimated cost instead of taking the
finite-difference step~\eqref{eq:update}. The inventory dynamics and
available observations are unchanged; the schedule below updates the
policy at geometrically spaced times.

Under Assumptions~\ref{ass:domain}--\ref{ass:lead}, consider any history
generated by adapted policies in $\Theta$. For $n\ge n_0$, let
$\hat\theta_n$ minimize $\Jhat_n$ over a deterministic finite
$\ell_\infty$ net of $\Theta$ with radius $r_n=(\log n/n)^{3/2}$.
Break ties by a fixed ordering to obtain an $\mathcal F_n$-measurable
policy. Choose a net point within $r_n$ of a global minimizer of $J$.
By the defining empirical inequality and Lemma~\ref{app:lem:modulus},
\begin{equation}\label{eq:regret-erm-gap}
\begin{aligned}
\E[J(\hat\theta_n)-J^\star]
&\le 2\E\!\left[\sup_{\theta\in\Theta}|\Jhat_n(\theta)-J(\theta)|\right]
  +Cr_n^{1/3}\\
&=O\!\left(\sqrt{\frac{\log n}{n}}\right).
\end{aligned}
\end{equation}
The rate follows from \eqref{eq:uniform-stopped} and Cauchy--Schwarz.
The same rate holds for a measurable $\varepsilon_n$-minimizer over
$\Theta$ with $\E\varepsilon_n=O(\sqrt{\log n/n})$, by replacing
$Cr_n^{1/3}$ with $\E\varepsilon_n$.

A central finite-difference update uses two simulator calls per
coordinate, for a total of $2d$ calls with $d$ policy parameters.
The exhaustive ERM implementation evaluates every policy in the net at
each update. At a fixed resolution, the number of net points can grow
exponentially with $d$, making exhaustive search costly in higher
dimensions.

For online operation, start with a fixed policy in $\Theta$ for $n_0$
periods. At each $n_j=n_0 2^j<T$, $j\ge0$, select $\hat\theta_{n_j}$
and deploy it for $\min\{n_j,T-n_j\}$ periods.
Equations~\eqref{eq:regret-block} and \eqref{eq:regret-erm-gap} then give
\[
R_T^{\mathrm{ERM}}
\le C\!\left(n_0+\log T+\sum_{j:\,n_j<T}\sqrt{n_j\log n_j}\right)
=O(\sqrt{T\log T}),
\]
where the geometric growth of $n_j$ bounds the sum by
$C\sqrt{T\log T}$.

\begin{figure}[htbp]
\centering
\caption{Operating regret of Block-SFD and DFD under i.i.d. demand ($L_k\equiv0$).}
\label{fig:regret-iid}
\includegraphics[width=\textwidth,keepaspectratio]{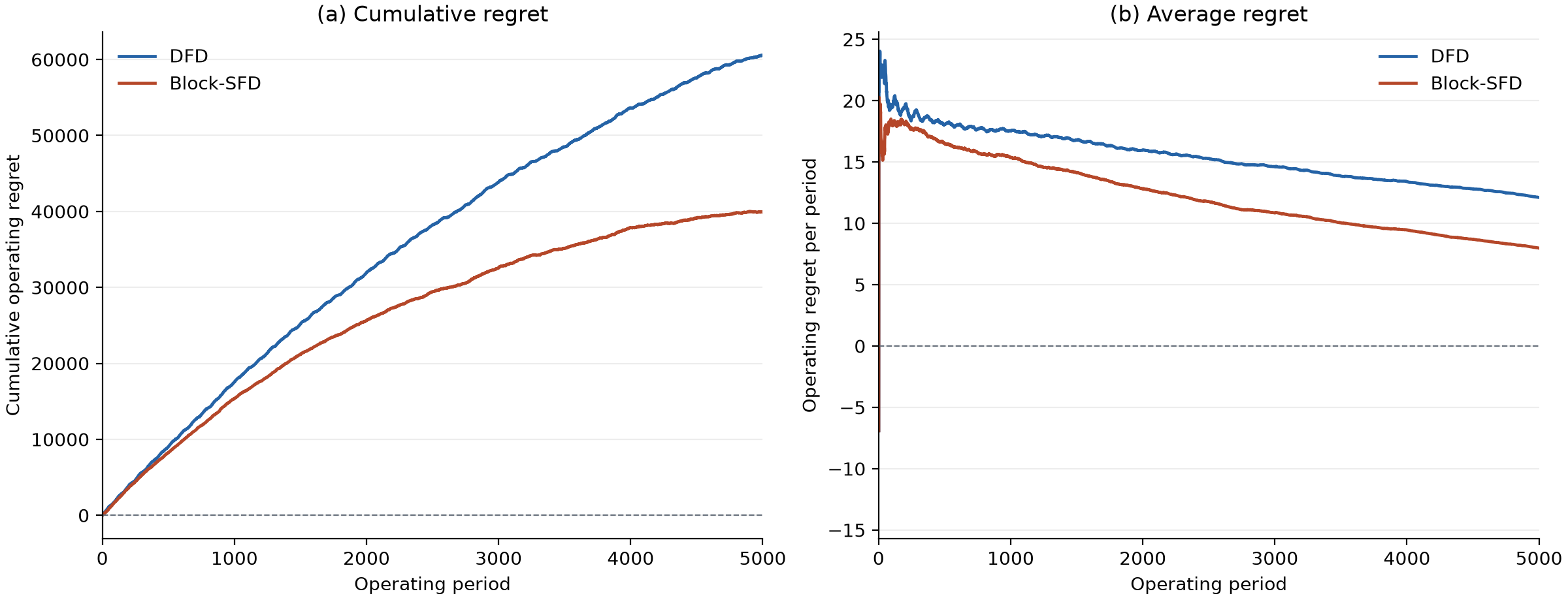}
\end{figure}

\begin{figure}[htbp]
\centering
\caption{Operating regret of Block-SFD and DFD under FGM-dependent demand and stochastic lead times.}
\label{fig:regret-fgm}
\includegraphics[width=\textwidth,keepaspectratio]{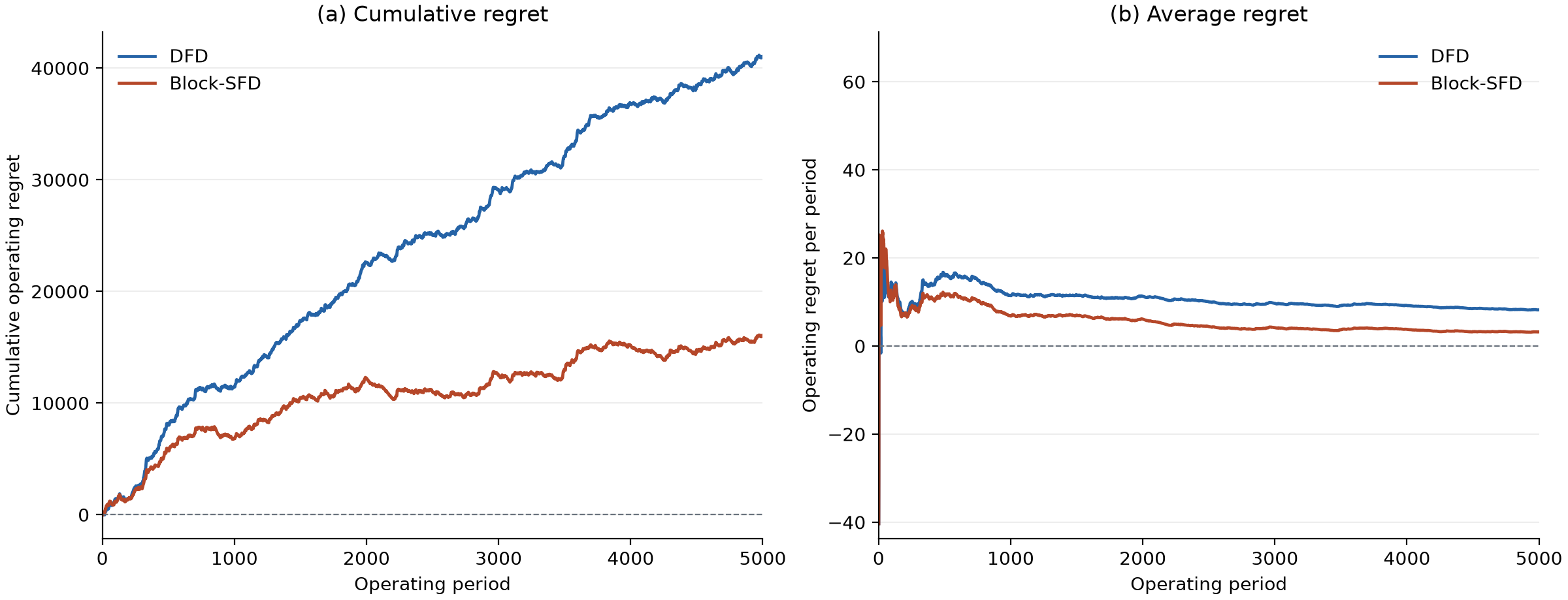}
\end{figure}

\begin{figure}[htbp]
\centering
\caption{Operating regret of Block-SFD and DFD under Markov-modulated demand and stochastic lead times.}
\label{fig:regret-markov}
\includegraphics[width=\textwidth,keepaspectratio]{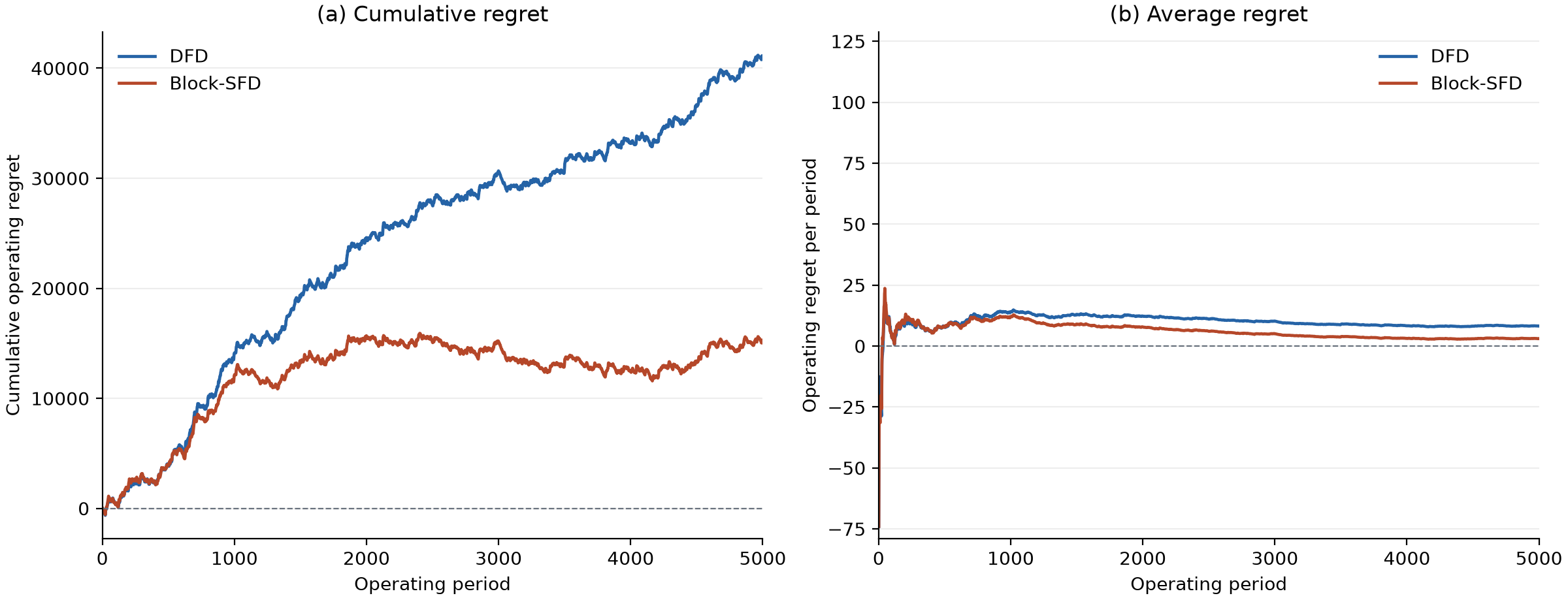}
\end{figure}

Figures~\ref{fig:regret-iid}--\ref{fig:regret-markov} plot cumulative
operating regret and average regret per period for Block-SFD and DFD
under the three settings of Section~\ref{sec:numerical}. In each setting,
the Block-SFD curve ends below the DFD curve.

\end{document}